\documentclass{article}

\usepackage{microtype}
\usepackage{graphicx}
\usepackage{subcaption}
\usepackage{booktabs}
\usepackage{multirow}
\usepackage{hyperref}

\usepackage[preprint]{icml2027}

\usepackage{amsmath}
\usepackage{amssymb}
\usepackage{mathtools}
\usepackage{amsthm}

\usepackage[capitalize,noabbrev]{cleveref}
\icmltitlerunning{AgenticDuplex: A Lightweight Agentic Full-Duplex Speech-to-Speech Framework}

\begin{document}

\twocolumn[
  \icmltitle{AgenticDuplex: A Lightweight Agentic Full-Duplex Speech-to-Speech Framework}

    \makeatletter
    \ificmlshowauthors
      \newcounter{@affilict}\setcounter{@affilict}{1}
      \newcounter{@affilkey}\setcounter{@affilkey}{2}
      \newcounter{@affilucas}\setcounter{@affilucas}{3}
      \setcounter{@affiliationcounter}{3}
    \fi
    \makeatother

    \begin{icmlauthorlist}
      \icmlauthor{Shoutao Guo}{ict,ucas}
      \icmlauthor{Mengyu Bu}{ict,ucas}
      \icmlauthor{Yan Zhou}{ict,ucas}
      \icmlauthor{Yun Hong}{ict,ucas}
      \icmlauthor{Yang Feng}{ict,key,ucas}
    \end{icmlauthorlist}

    \icmlaffiliation{ict}{Key Laboratory of Intelligent Information Processing, Institute of Computing Technology, Chinese Academy of Sciences
    (ICT/CAS)}
    \icmlaffiliation{key}{Key Laboratory of AI Safety, Chinese Academy of Sciences}
    \icmlaffiliation{ucas}{University of Chinese Academy of Sciences, Beijing, China}
    \icmlcorrespondingauthor{Yang Feng}{fengyang@ict.ac.cn}

  % \begin{icmlauthorlist}
  %   \icmlauthor{Anonymous Author}{anon}
  % \end{icmlauthorlist}

  % \icmlaffiliation{anon}{Anonymous Institution}
  % \icmlcorrespondingauthor{Anonymous Author}{anonymous@example.com}

  \icmlkeywords{Full-Duplex Speech, Spoken Dialogue Systems, Tool-Using Agents, Weight-Space Merging, ICML}

\makeatletter
  \ificmlshowauthors
    \vskip 0.12in
    \centering
    {\small\url{https://github.com/ictnlp/AgenticDuplex}}
    \vskip 0.18in
  \else
    \vskip 0.3in
  \fi
\makeatother
]

\printAffiliationsAndNotice{}

\begin{abstract}
End-to-end full-duplex speech models continuously process incoming audio and autonomously decide when to listen and speak, enabling more natural interaction than turn-based cascades. However, full-duplex dialogue demands second-level immediacy, whereas agentic tasks require long-horizon reasoning, schema binding, and variable-latency tool execution. Existing approaches either embed tools inside monolithic acoustic models, which scales poorly under spoken disfluency, or train collaborative architectures with tens of thousands of hours of supervised fine-tuning and costly reinforcement learning. We propose \textbf{AgenticDuplex}, a lightweight agentic full-duplex framework that decouples floor control from asynchronous tool execution while utilizing only 1{,}082 hours of speech. AgenticDuplex combines a minimalist 1s-clock delegation interface, a two-stage distractor-aware training strategy, and a non-blocking harness with optional causal speech recognition grounding and instant mid-turn barge-in abort. Across multiple benchmarks spanning duplex agentic evaluation, full-duplex interaction, and spoken dialogue, AgenticDuplex achieves frontier open-source performance, matches or surpasses leading proprietary real-time systems in several aspects, and preserves general spoken intelligence with sub-second steady-state speaking latency.
\end{abstract}

\section{Introduction}\label{sec:intro}

Spoken dialogue systems aim to enable natural, low-latency voice interaction between humans and machines. Earlier assistants cascaded automatic speech recognition (ASR), a large language model (LLM), and text-to-speech synthesis (TTS) \citep{shen2023hugginggpt,huang2023audiogpt}, relying on external voice activity detection (VAD) \citep{silero2024vad} to detect turn boundaries. Subsequent end-to-end speech language models reduced transcription bottlenecks and improved paralinguistic perception \citep{openai2024gpt4o,fang2025llamaomni,fang2025llamaomni2,zeng2024glm4voice,xu2025qwen25omni,qwen2025qwen3omni}, yet remained turn-based and blind to user audio while speaking. Full-duplex speech models instead process incoming speech continuously and autonomously decide when to listen, speak, or yield the floor \citep{defossez2024moshi,ma2024lslm,wang2025freezeomni,fang2026baylingduplex,cui2026minicpmo45}, overcoming VAD-induced boundary errors.

However, full-duplex interaction and agentic tasks impose fundamentally opposing temporal requirements. Fluid full-duplex dialogue requires second-level immediacy: handling within-utterance pauses, ignoring brief backchannels and background distractors, and yielding immediately upon genuine user barge-in \citep{lin2025fdbv1,lin2025fdbv15}. In contrast, agentic tasks demand long-horizon multi-step reasoning, structured tool schema binding, state rollback under self-corrections, and variable-latency external execution \citep{yao2023react,schick2023toolformer,lin2026fdbv3}. Because multi-step execution stalls synchronous audio generation, single-model full-duplex backbones struggle to support native tool calling without blocking floor control, undermining their practical advantage over cascaded pipelines.

Recent efforts to bridge full-duplex interaction and agentic execution follow two main paradigms. The first embeds tool invocation directly into a monolithic or multi-channel acoustic backbone \citep{zhang2026duplexsla,balam2026voicechat}; however, encoding complex tool schemas and multi-step execution inside the speech model scales poorly with growing external tool sets and suffers from argument errors under disfluencies such as false starts and self-corrections. The second pairs a fast full-duplex frontend with an asynchronous reasoning backend \citep{liang2026voxmind,ji2026gander,ant2026venus,lin2026stepaudio3,bao2026qwenaudio31,deng2026qwenaudioagent,yu2026salmonnduo,wang2026jarvis,li2026amphionlive,wu2026xlive,hu2026frontendbackend}. Although decoupling removes the synchronous bottleneck, existing collaborative systems typically rely on heavy supervised fine-tuning (tens of thousands of hours of duplex audio) and costly reinforcement learning to jointly instill turn timing, distractor immunity, and delegation, raising training barriers and risking catastrophic forgetting of spoken intelligence.

Therefore, we propose \textbf{AgenticDuplex}, a lightweight agentic full-duplex speech-to-speech framework built on MiniCPM-o 4.5 \citep{cui2026minicpmo45} to realize efficient collaboration between a full-duplex model and an asynchronous agentic backend, requiring only 1{,}082 hours of speech and $1.32\%$ trainable parameters. On the one hand, we equip the base full-duplex model to delegate agentic requests and receive final backend-generated content; to instill these capabilities alongside overlap robustness, we build a full-duplex agentic data generation pipeline and a lightweight multi-stage training strategy. On the other hand, to coordinate the full-duplex model with heterogeneous agentic backends, we design a minimalist non-blocking harness supporting pluggable backend configurations: it converts delegation triggers into asynchronous agentic tasks (optionally with causal ASR grounding) and returns completed content to the full-duplex model for timely spoken delivery with instant barge-in abort.

Evaluations across multiple duplex agentic, full-duplex interaction, and spoken dialogue benchmarks show that AgenticDuplex achieves state-of-the-art open-source agentic performance, matches or surpasses leading proprietary real-time systems in several aspects, and preserves general spoken intelligence. Our main contributions are:
\begin{itemize}
    \item \textbf{Agentic Data Pipeline and Multi-Stage Training.} We extend a base full-duplex model with schema-agnostic delegation and result incorporation via a unified 1s-unit data pipeline and lightweight multi-stage training, preserving spoken intelligence.
    \item \textbf{Minimalist Non-Blocking Harness.} We design a backend-agnostic harness converting delegation triggers into parallel agentic tasks (with optional causal ASR grounding) and returning normalized content for timely delivery with atomic barge-in abort.
    \item \textbf{Comprehensive Empirical Verification.} Across duplex agentic, full-duplex interaction, and spoken dialogue benchmarks plus streaming latency profiling, we verify robust tool use, overlap immunity, preserved spoken intelligence, and real-time efficiency.
\end{itemize}

\begin{figure*}[t]
    \centering
    \includegraphics[width=0.95\textwidth]{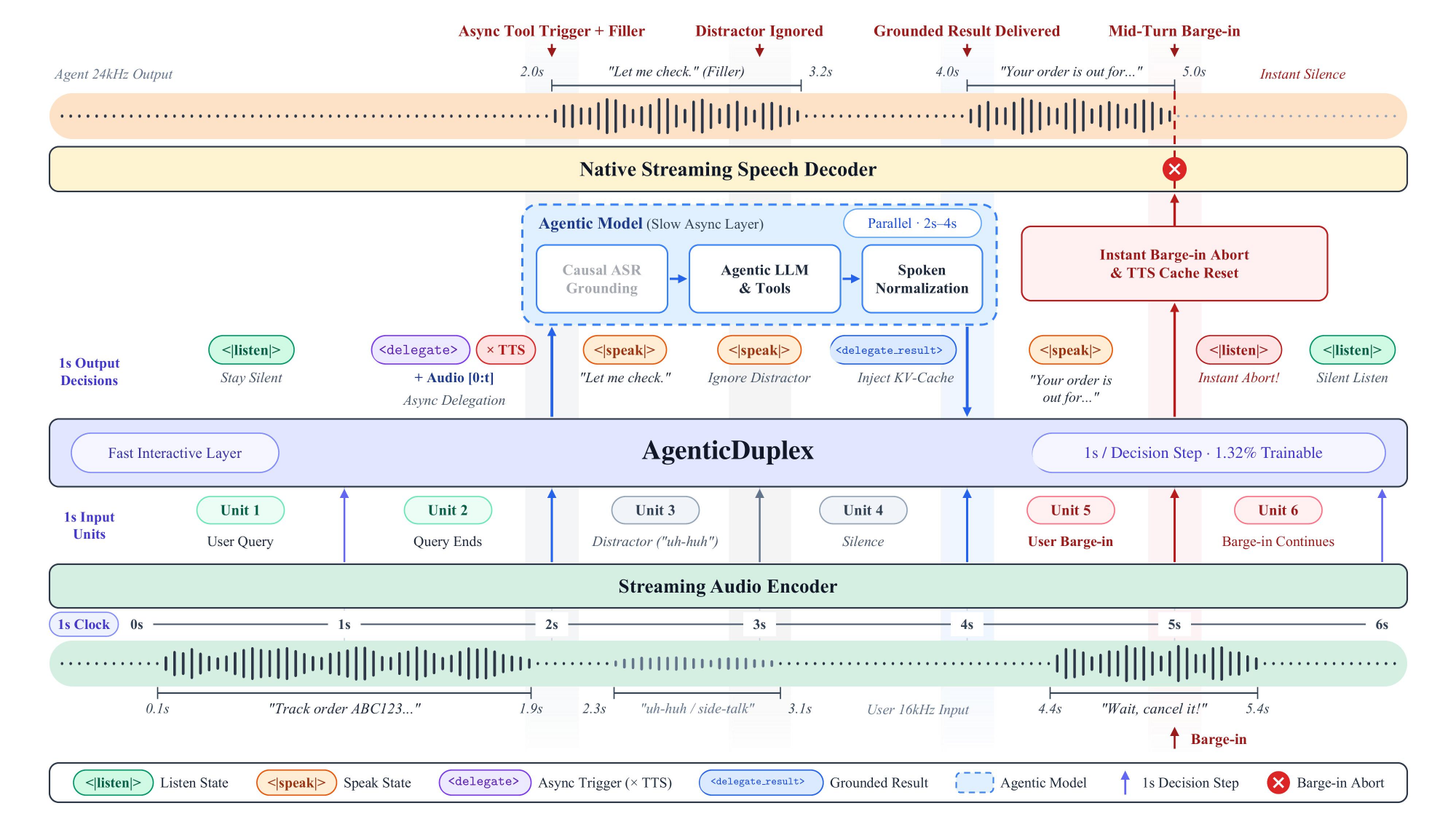}
    \caption{Overview of AgenticDuplex over a 0\,s--6\,s interaction. On a 1s clock, AgenticDuplex (Fast Interactive Layer) encodes 1s user speech units and emits streaming decisions for the native speech decoder. At 2\,s, a TTS-masked \texttt{<delegate>} call dispatches the parallel Agentic Model (with optional grayed-out Causal ASR Grounding over causal audio \texttt{[0:t]}) while voicing a brief filler and ignoring a 3\,s distractor. At 4\,s, normalized \texttt{<delegate\_result>} enters the live KV cache for the grounded reply, and user barge-in at 4.4\,s triggers instant abort and TTS cache reset upon the 5\,s \texttt{<|listen|>} decision.}
    \label{fig:method}
\end{figure*}

\section{Related Work}\label{sec:related}

\paragraph{End-to-End and Full-Duplex Spoken Dialogue Models.}
Traditional voice assistants cascade ASR, an LLM, and TTS \citep{shen2023hugginggpt,huang2023audiogpt} with external VAD \citep{silero2024vad} for turn segmentation. End-to-end speech-language models unify spoken understanding and generation to lower latency and retain acoustic cues \citep{openai2024gpt4o,fang2025llamaomni,fang2025llamaomni2,xie2024miniomni,xie2024miniomni2,zeng2024glm4voice,xu2025qwen25omni,qwen2025qwen3omni,chen2025minmo,kimi2025kimiaudio}, yet remain turn-based. Full-duplex models instead internalize interaction timing via dual-channel token streams, synchronized clocks, or native state prediction \citep{nguyen2023dgslm,ma2024lslm,veluri2024syncllm,defossez2024moshi,zhang2024omniflatten,yu2024salmonnomni,wang2025freezeomni,hu2025salmduplex,wang2025ntpp,wang2024duplex,zhang2024duplex,roy2026personaplex,fang2026baylingduplex,cui2026minicpmo45}. However, optimizing
for synchronous immediacy makes long-horizon multi-step
tool execution stall floor control; AgenticDuplex instead equips MiniCPM-o 4.5 \citep{cui2026minicpmo45} with lightweight delegation and result incorporation.

\paragraph{Agentic Voice Assistants and Spoken Benchmarks.}
Text-based agents interleave reasoning with tool calls \citep{yao2023react,schick2023toolformer}, supported by multi-turn tool corpora \citep{prabhakar2025apigenmt,liu2025toolace,qian2025userbench}. Extending tool use to real-time speech follows two paradigms. Monolithic models such as DuplexSLA \citep{zhang2026duplexsla} and NemotronLabs VoiceChat \citep{balam2026voicechat} embed tool calls in acoustic channels, scaling poorly with tool schemas and faltering under disfluency. Collaborative fast--slow frameworks instead decouple real-time floor control from an asynchronous backend \citep{liang2026voxmind,ji2026gander,ant2026venus,lin2026stepaudio3,bao2026qwenaudio31,deng2026qwenaudioagent,yu2026salmonnduo,wang2026jarvis,li2026amphionlive,wu2026xlive,hu2026frontendbackend}. Yet existing collaborative systems \citep{ji2026gander, li2026amphionlive, bao2026qwenaudio31} typically demand heavy data, complex orchestration, or costly reinforcement learning. In contrast, AgenticDuplex pairs a lightweight agentic data pipeline and multi-stage training (1{,}082 hours) with a minimalist non-blocking harness supporting pluggable backends, optional causal ASR grounding, spoken normalization, and atomic barge-in abort. Recent benchmarks evaluate turn-taking, overlap, and agentic dialogue \citep{lin2025fdbv1,lin2025fdbv15,lin2026fdbv2,lin2026fdbv3,zhang2025mtrduplexbench,ma2026duplexmpe,he2026interactionbench}, as well as general spoken dialogue \citep{chen2024voicebench,yan2025urobench}.

\paragraph{Parameter-Efficient Adaptation and Weight-Space Merging.}
Adapting a pretrained full-duplex model on modest data risks degrading spoken intelligence and turn-taking. LoRA \citep{hu2022lora} constrains parameter updates, WiSE-FT \citep{wortsman2022wiseft} interpolates weights for robustness, and LoRA Soups (CAT) \citep{prabhakar2025lorasoups} composes adapters without cross-term interference. In speech, Speech-FT \citep{lin2025speechft} interpolates speech encoders, and \citet{hsiao2025forgetting} study forgetting in half-duplex speech models. AgenticDuplex brings parameter-efficient adaptation and weight-space merging into multi-stage full-duplex S2S training, preserving spoken intelligence while balancing barge-in responsiveness and distractor immunity without retraining or extra cost.

\section{Method}\label{sec:method}

To support both real-time voice interaction and long-horizon agentic tasks, \textbf{AgenticDuplex} pairs a schema-agnostic full-duplex frontend on a 1s clock with a minimalist non-blocking harness. As shown in \cref{fig:method}, we extend a base full-duplex model so it can delegate tasks to pluggable agentic backends and speak back their results. Below, we first introduce the overall framework and real-time workflow in \cref{sec:framework}, then describe how we build the training data in \cref{sec:data}, and finally present our multi-stage training and weight-space merging method in \cref{sec:training}.

\subsection{Overall Framework and Real-Time Workflow}\label{sec:framework}

\paragraph{1s-Unit Streaming Encoding and Minimalist Delegation Interface.}
AgenticDuplex builds on 8B MiniCPM-o 4.5 \citep{cui2026minicpmo45}, which combines a frozen streaming Whisper-medium encoder $E_{\mathrm{stream}}$ \citep{radford2023whisper}, a trainable audio projection layer $P_\phi$, an autoregressive LLM, and a native speech decoder. On a fixed \textbf{1s-Clock} with step size $\Delta=1\,\mathrm{s}$ and sampling rate $S=16\,\mathrm{kHz}$, the sample boundary at step $t$ is $\tau_t=tS\Delta$. The incoming user waveform $\mathbf{x}$ is cut into consecutive \textbf{1s-Units} $x_t=\mathbf{x}[\tau_{t-1}:\tau_t)$, encoded into acoustic features $h_t$ with recurrent state $e_t$, and projected into audio embeddings $u_t$:
\begin{equation}
(h_t,e_t)=E_{\mathrm{stream}}(x_t,e_{t-1}),\qquad u_t=P_\phi(h_t).
\label{eq:stream_enc}
\end{equation}
Given $u_t$, the full-duplex LLM, referred to below as the \textbf{Fast Interactive Layer} $F_\theta$, decides when to speak or listen, whether to delegate a task, and what to say to the user. To stay independent of external tool schemas, $F_\theta$ uses only four control symbols. Specifically, \texttt{<|listen|>} keeps the model silent or stops ongoing speech, \texttt{<|speak|>} speaks while continuing to listen, \texttt{<delegate>} sends a short natural-language task instruction $q_t$ without triggering TTS, and \texttt{<delegate\_result>} brings the completed backend output back into context. Unlike tool calls and raw tool results in conventional text agents, \texttt{<delegate>} and \texttt{<delegate\_result>} act solely as high-level task delegation and result delivery channels. At each step $t$, $F_\theta$ updates the live KV cache $K_{t-1}$ with $u_t$ and any ready delegation result $R_t$:
\begin{equation}
(d_t,c_t,y_t,K_t)=F_\theta(K_{t-1},u_t,R_t),
\label{eq:fast_step}
\end{equation}
where $d_t\in\{\mathrm{listen},\mathrm{speak}\}$ controls turn timing, $c_t\in\{\varnothing,q_t\}$ is an optional delegation instruction, and $y_t$ is the output text. Whenever $c_t\neq\varnothing$, the \texttt{<delegate>} span is hidden from TTS; the harness sends $q_t$ to the backend agent while $F_\theta$ immediately speaks a short filler to cover the wait and keeps tracking user speech and filtering out distractors.

\paragraph{Minimalist Non-Blocking Agentic Harness.}
The harness coordinates $F_\theta$ with pluggable backend agents so slow multi-step execution never blocks the 1s-Clock. As shown in \cref{fig:method}, it consists of three modules: an asynchronous dispatcher with an optional \textbf{Causal ASR Grounding} plug-in, a backend-agnostic \textbf{Agentic LLM \& Tools} executor $\mathcal{A}$, and a deterministic \textbf{Spoken Normalization} module $\mathcal{N}$ with a response inbox. Once $F_\theta$ emits a delegation instruction $c_t=q_t$, the dispatcher launches a parallel worker carrying $q_t$ and the strictly causal audio prefix $a_t=\mathbf{x}[0:\tau_t)$. A binary switch $g\in\{0,1\}$ controls the optional grounding plug-in: setting $g=0$ passes $q_t$ directly for lowest latency, whereas setting $g=1$ also transcribes $a_t$ with Whisper-large-v3 \citep{radford2023whisper} to improve accuracy on rare proper nouns and alphanumeric codes:
\begin{equation}
b_t^{(g)} = q_t \;\text{if } g=0,\quad \bigl(q_t,\operatorname{ASR}(a_t)\bigr) \;\text{if } g=1.
\label{eq:slow_input}
\end{equation}
The pluggable backend $\mathcal{A}$, instantiated with Qwen3.8-27B by default, handles tool schema binding and multi-step execution to produce the raw answer $z_t$. Next, $\mathcal{N}$ converts written formats such as currencies, decimals, years, and IDs into speakable English and wraps the text into a \texttt{<delegate\_result>} block:
\begin{equation}
z_t=\mathcal{A}(b_t^{(g)}),\qquad m_t=\operatorname{Wrap}_{\mathrm{res}}(\mathcal{N}(z_t)).
\label{eq:slow_norm}
\end{equation}
Finally, the harness places $m_t$ into the inbox and injects it into $F_\theta$'s live KV cache as $R_j$ at the next step boundary $\tau_j$ without rolling back intervening turns, so $F_\theta$ can speak the answer at the right moment.

\paragraph{Native Streaming Decoding and Instant Barge-in Abort.}
For $24\,\mathrm{kHz}$ streaming audio output, AgenticDuplex keeps MiniCPM-o 4.5's native decoder built from $25\,\mathrm{Hz}$ \texttt{minicpmtts} and CosyVoice2 \texttt{Token2wav} \citep{du2024cosyvoice2}. Because the default streaming loop ignores mid-turn \texttt{<|listen|>} switches while speech is being synthesized, we add an atomic \textbf{Instant Barge-in Abort \& TTS Cache Reset}. Upon a 1s-clock \texttt{<|listen|>} decision during active or buffered speech (within one 1s unit of barge-in onset), the system stops speech-token generation immediately, applies a $20\,\mathrm{ms}$ cosine fade-out while dropping buffered frames, and resets only the TTS and vocoder caches while keeping the LLM KV cache $K_t$ intact. Normal turn endings marked by \texttt{<|turn\_eos|>} use an interruptible tail drain; the full inference loop is given in \cref{alg:AgenticDuplex} of Appendix~\ref{app:algo}.

\subsection{Training Data Construction}\label{sec:data}

\paragraph{Agentic Duplex Data Synthesis Pipeline.}
To create full-duplex agentic training data from public text corpora, we collect multi-turn tool-use datasets including APIGen-MT \citep{prabhakar2025apigenmt}, GlaiveFC, and ToolACE \citep{liu2025toolace}. Each text trajectory contains interleaved user queries, structured tool calls, recorded observations, and assistant responses, which our pipeline turns into a continuous 1s-unit duplex episode in four steps.
First, for \emph{spoken decomposition}, a local Qwen3.8-27B model rewrites user turns into natural spoken phrasing and separates frontend and backend actions: casual turns are answered directly, while actionable turns emit a schema-free \texttt{<delegate>} instruction and a brief filler as the backend replays recorded observations to generate clarifications or final answers.
Second, for \emph{user speech synthesis and verification}, multi-speaker Qwen3-TTS \citep{qwen2026tts} renders each user turn using one fixed voice per dialogue, and Whisper-large-v3 \citep{radford2023whisper} checks accuracy on names and alphanumeric IDs, re-synthesizing any failed clip.
Third, for \emph{latency estimation and user-channel silence insertion}, rather than assuming instant tool execution, we measure actual local backend latency along with reference assistant TTS synthesis and playback durations via Qwen3-TTS. To build a continuous $16\,\mathrm{kHz}$ user waveform on the 1s clock, we insert matching silence into the user audio channel across both the backend wait window, where $F_\theta$ stays in \texttt{<|listen|>} after the filler, and the assistant playback window, scheduling the next user turn $500\,\mathrm{ms}$ after playback ends.
Fourth, for \emph{result injection and unit supervision}, each completed \texttt{<delegate\_result>} is injected at the first 1s boundary after its arrival time, supervising $F_\theta$ to switch to \texttt{<|speak|>} and deliver the grounded reply while masking loss on input audio and injected tokens under strict causality checks. This pipeline produces $521.7$ hours of agentic duplex data.

\paragraph{Unified Corpus and Distractor Augmentation.}
Combining this agentic split with $559.9$ hours of general duplex dialogue from InstructS2S \citep{fang2025llamaomni}, interruption dialogues (\texttt{general\_interrupt}), and Fisher \citep{cieri2004fisher} gives $55{,}929$ training episodes totaling $1{,}081.57$ hours (including inserted wait and playback silence), plus $496$ disjoint validation episodes detailed in Appendix~\ref{app:corpus}. All episodes use \emph{Dual System Prompts}, namely an \textit{Agentic} prompt and a \textit{General} prompt, to separate task delegation from everyday conversation, and are augmented online with ambient room noise and random gain jitter. To help the model tell genuine user barge-in apart from non-directed speech, we build a disjoint distractor bank of $918$ clips totaling $48.6\,\mathrm{min}$ of backchannels, background speech, and side-talk strictly from Fisher training excerpts and multi-speaker Qwen3-TTS. During training, we randomly overlay these distractors onto general dialogue episodes in two positions: mid-speech, where the target stays \texttt{<|speak|>} so the model talks through brief backchannels and ambient voices, and inside $6\,\mathrm{s}$ of post-turn silence, where the target stays \texttt{<|listen|>} so the model remains quiet during non-directed speech. Genuine interruption episodes are kept clean to preserve true barge-in sensitivity.

\subsection{Multi-Stage Training and Weight-Space Merging}\label{sec:training}

\paragraph{Parameter-Efficient Adaptation and Weighted Objective.}
To add task delegation and overlap robustness while keeping MiniCPM-o 4.5's general spoken intelligence and voice quality intact, we freeze $E_{\mathrm{stream}}$, the vision encoder, and the native TTS stack. We update $1.32\%$ of the model parameters, consisting of LoRA adapters \citep{hu2022lora} on $F_\theta$ with parameters $\theta$ and the audio projection layer $P_\phi$ with parameters $\phi$. For a $T$-unit episode, let $o_t=(o_{t,1},\dots,o_{t,L_t})$ be the tokenized frontend outputs $(d_t,c_t,y_t)$ from \cref{eq:fast_step} at step $t$, and let $o_{<t,k}=(o_{<t},o_{t,<k})$ denote all preceding frontend tokens. Because steady \texttt{<|listen|>} frames make up most of continuous speech, we train $\theta$ and $\phi$ with a class-weighted cross-entropy loss:
\begin{equation}
\mathcal{L} = -\frac{1}{Z}\sum_{t,k} w_{t,k}\log p_{\theta,\phi}\bigl(o_{t,k}\mid o_{<t,k},u_{\le t},R_{\le t}\bigr),
\label{eq:loss}
\end{equation}
where $Z=\sum_{t,k} w_{t,k}$, and $p_{\theta,\phi}$ is the autoregressive distribution of $F_\theta$ conditioned on projected audio units $u_{\le t}$ from $P_\phi$ and injected delegation results $R_{\le t}$, with initial state $d_0=\mathrm{listen}$. Each token weight $w_{t,k}$ takes one of four disjoint values: $w_{\mathrm{listen}}$ for steady listening when $d_t=d_{t-1}=\mathrm{listen}$, $w_{\mathrm{speak}}$ for steady speaking when $d_t=d_{t-1}=\mathrm{speak}$ and for response tokens $y_t$, a higher $w_{\mathrm{trans}}$ for turn-state transition control tokens when $d_t\neq d_{t-1}$ such as speaking onset or barge-in stop, and a higher $w_{\mathrm{del}}$ for \texttt{<delegate>} tokens when $c_t\neq\varnothing$. Full training hyperparameters are listed in Appendix~\ref{app:corpus}.

\paragraph{Two-Stage Distractor-Aware Adaptation.}
Rather than asking a single training run to satisfy competing acoustic goals, we adapt $\theta$ and $\phi$ in two stages. \emph{Stage~I} trains on a balanced mix of agentic and general duplex dialogues to learn responsive 1s turn-taking, genuine barge-in handling, task delegation, and grounded spoken delivery, producing $\theta_{\mathrm{I}}$ and $\phi_{\mathrm{I}}$. Although highly responsive, this model is still easily triggered by background speech and brief backchannels. \emph{Stage~II} continues from $\theta_{\mathrm{I}}$ and $\phi_{\mathrm{I}}$ with a lower learning rate and turns on online two-position distractor mixing from \cref{sec:data}, yielding $\theta_{\mathrm{II}}$ and $\phi_{\mathrm{II}}$. This second stage stays steady under non-directed distractors while remaining attentive to the user, though it becomes slightly more conservative on genuine mid-turn barge-in.

\paragraph{Post-Training Weight-Space Merging.}
Since Stage~I is stronger on barge-in responsiveness and delegation fluency while Stage~II is stronger on distractor rejection within the same warm-started basin, we combine them without retraining via post-training linear weight interpolation following WiSE-FT \citep{wortsman2022wiseft}:
\begin{equation}
\theta_\alpha = (1-\alpha)\theta_{\mathrm{I}} + \alpha\theta_{\mathrm{II}}, \qquad \phi_\alpha = (1-\alpha)\phi_{\mathrm{I}} + \alpha\phi_{\mathrm{II}},
\label{eq:wiseft_target}
\end{equation}
where $\alpha\in[0,1]$ controls the balance between responsiveness and distractor immunity. Because directly averaging LoRA matrix factors introduces cross-term distortion, we build the exact linear combination $\theta_\alpha$ through rank-preserving LoRA concatenation \citep{prabhakar2025lorasoups} and fold the merged weights directly into the base LLM.

\section{Experiments}\label{sec:experiments}

\begin{table*}[t]
\caption{FDB v3.0 end-to-end agentic evaluation. All metrics except Task Lat are percentages; Task Lat reports mean seconds from turn end to the start of the key-information sentence over $97$ non-interrupted recordings (descriptive across papers), and Early Intr denotes premature assistant starts under the official 2\,s-pause endpoint rule. Baseline results are from \citet{lin2026fdbv3} ($^\dagger$), \citet{bao2026qwenaudio31} ($^\ddagger$, latency not reported), \citet{li2026amphionlive} ($^\S$, only strict Pass@1 reported), and \citet{ji2026gander} ($^\P$, latency not reported). All AgenticDuplex runs use native S2S and Spoken Normalization on the simulated benchmark timeline; Whisper denotes optional causal input grounding.}
\label{tab:fdb_v3}
\centering
\scriptsize
\setlength{\tabcolsep}{3.2pt}
\begin{tabular*}{\textwidth}{@{\extracolsep{\fill}}lccccccc@{}}
\toprule
System / Backend & Pass@1 $\uparrow$ & Tool F1 $\uparrow$ & Arg Acc $\uparrow$ & Resp Qual $\uparrow$ & Turn-Take $\uparrow$ & Early Intr $\downarrow$ & Task Lat $\downarrow$ \\
\midrule
\multicolumn{8}{@{}l}{\textit{Closed, open, and cascaded baselines}} \\
Cascaded (Whisper--GPT-4o--TTS)$^\dagger$ & 45.0 & 80.3 & 56.2 & 60.0 & \textbf{100.0} & 33.0 & 10.12s \\
Gander (open)$^\P$ & 40.0 & 75.9 & 50.3 & 49.0 & \textbf{100.0} & 8.0 & --- \\
AmphionLive-1.0-9B (open)$^\S$ & 52.0 & --- & --- & --- & --- & --- & --- \\
Gemini Live 2.5$^\dagger$ & 49.0 & 78.6 & 59.3 & 55.4 & 92.0 & 14.1 & 7.26s \\
Gemini Live 3.1$^\dagger$ & 54.0 & 81.7 & 58.8 & 71.8 & 78.0 & 19.2 & \textbf{4.25s} \\
Qwen-Audio-3.1-Realtime$^\ddagger$ & 54.0 & 93.7 & 62.6 & 69.7 & 99.0 & 11.1 & --- \\
GPT-Realtime-2$^\ddagger$ & 56.0 & 96.1 & 66.0 & \textbf{88.0} & \textbf{100.0} & 10.0 & --- \\
Qwen-Audio-3.0-Realtime$^\ddagger$ & 57.0 & 88.7 & 64.0 & 58.0 & \textbf{100.0} & 17.0 & --- \\
GPT-Realtime$^\dagger$ & 60.0 & 87.6 & 68.0 & 79.2 & 96.0 & 13.5 & 6.89s \\
SeedDuplex 1.2.6.1$^\ddagger$ & 60.0 & 97.6 & \textbf{72.6} & 78.1 & 96.0 & 4.2 & --- \\
\midrule
\multicolumn{8}{@{}l}{\textit{AgenticDuplex ($\alpha=0.85$)}} \\
AgenticDuplex + deepseek-v4.1-flash-1017 & 57.0 & 96.5 & 67.5 & 60.0 & \textbf{100.0} & \textbf{3.0} & 6.72s \\
AgenticDuplex + Qwen3.8-27B (Native) & 58.0 & \textbf{97.7} & 66.2 & 59.0 & \textbf{100.0} & \textbf{3.0} & 6.50s \\
\textbf{AgenticDuplex + Whisper + Qwen3.8-27B} & \textbf{62.0} & 97.0 & 68.7 & 59.0 & \textbf{100.0} & \textbf{3.0} & 7.52s \\
\bottomrule
\end{tabular*}
\end{table*}

\subsection{Experimental Setup}\label{sec:setup}

\paragraph{Training Setup.}
AgenticDuplex adapts 8B MiniCPM-o 4.5 \citep{cui2026minicpmo45} by updating $1.32\%$ of the training instance's parameters via rank-32 LoRA on the LLM and full audio-projection tuning. We train on $55{,}929$ episodes totaling $1{,}081.57$ hours with $496$ validation episodes and a disjoint $918$-entry distractor bank. Training uses BF16 PyTorch DDP with AdamW. Unless noted, we evaluate the merged $\alpha=0.85$ weights; full hyperparameters appear in Appendix~\ref{app:corpus}.

\paragraph{Comparison Systems.}
We compare three groups of systems. First, we include cascaded and proprietary baselines from official benchmarks: the Whisper--GPT-4o--TTS cascade, GPT-Realtime and GPT-Realtime-2, Gemini Live 2.0, 2.5, and 3.1, SeedDuplex 1.2.6.1, and Qwen-Audio-3.0-Realtime and Qwen-Audio-3.1-Realtime \citep{bao2026qwenaudio31}. Second, we compare against open-source full-duplex models: Moshi \citep{defossez2024moshi}, Freeze-Omni \citep{wang2025freezeomni}, PersonaPlex \citep{roy2026personaplex}, Gander \citep{ji2026gander}, AmphionLive-1.0-9B \citep{li2026amphionlive}, and base MiniCPM-o 4.5 \citep{cui2026minicpmo45}. Third, we evaluate AgenticDuplex at $\alpha=0.85$ across all benchmarks, pairing the harness with Qwen3.8-27B, causal Whisper-large-v3 grounded Qwen3.8-27B, or deepseek-v4.1-flash-1017 \citep{deepseekai2026deepseekv41flashpushinglimitskv}. Unless otherwise specified, we use Qwen3.8-27B as the sole backend model in the following experiments.

\paragraph{Evaluation Benchmarks.}
We evaluate AgenticDuplex on three aspects. For duplex agentic execution, Full-Duplex-Bench (FDB) v3.0 \citep{lin2026fdbv3} contains $100$ disfluent recordings across $79$ scenario IDs and $12$ speakers ($66$ single-tool, $34$ multi-tool) scored by the official GPT-4o judge \citep{openai2024gpt4o} over tool trajectories and Parakeet ASR transcripts. For full-duplex interaction, FDB v1.5 \citep{lin2025fdbv15} evaluates $498$ clean/overlap pairs ($996$ tracks) via GPT-4o, while FDB v1.0 \citep{lin2025fdbv1} tests $727$ clips covering synthetic and CANDOR pauses \citep{reece2023candor}, backchannels, smooth turn-taking, and interruption. For general spoken intelligence preservation, we evaluate VoiceBench \citep{chen2024voicebench} across nine subsets totaling $7{,}346$ examples under 1s streaming S2T decoding against untuned Base MiniCPM-o 4.5.

\subsection{Duplex Agentic Evaluation}\label{sec:fdb_v3}

As shown in \cref{tab:fdb_v3}, AgenticDuplex achieves the frontier overall task completion and tool selection performance on FDB v3.0, surpassing open-source baselines such as Gander and AmphionLive-1.0-9B as well as proprietary and cascaded systems. Beyond task completion accuracy, its 1s semantic turn-taking and distractor-aware adaptation provide steady floor control under disfluent speech. Rather than cutting users off during hesitations, false starts, or self-corrections that require state rollback, the frontend waits briefly across pauses so key parameters are captured before delegation, yielding consistently complete turn-taking and very few premature interruptions. Overlapping brief spoken fillers with non-blocking backend execution also keeps end-to-end latency competitive while leaving the speech frontend decoupled from external tool schemas.

Comparing the three backend configurations reveals three clear findings. First, Turn-Take and Early Intr stay identical across all three settings because they share the same 8B full-duplex frontend, which governs turn initiation and pause waiting before any backend result returns; this confirms that our harness cleanly separates conversational timing from backend choice. Second, swapping Qwen3.8-27B for deepseek-v4.1-flash-1017 slightly lowers tool selection and overall Pass@1 while yielding slightly higher Argument Accuracy and Response Quality. Because our agentic training data in \cref{sec:data} is synthesized with Qwen3.8-27B, the frontend's concise \texttt{<delegate>} phrasings align more closely with Qwen3.8-27B's tool-calling conventions, whereas deepseek-v4.1-flash-1017 produces cleaner natural-language summaries that survive streaming speech synthesis more reliably. Third, enabling optional causal Whisper-large-v3 grounding noticeably improves argument accuracy and overall task completion rate. While the lightweight frontend reliably captures user intent from raw speech, compressing disfluent utterances into a brief \texttt{<delegate>} instruction can occasionally drop or distort exact alphanumeric IDs, rare proper nouns, or self-corrected parameters; providing a more accurate causal transcript of the audio prefix lets the backend verify exact slot values without lookahead. Finally, lower Response Quality relative to top proprietary full-duplex systems reflects concise streaming summaries and post-execution delivery errors (detailed in Appendix~\ref{app:diagnostics}), highlighting the value of scaling frontend capacity and training data quality.

\subsection{Full-Duplex Interaction: Overlap and Turn-Taking}\label{sec:fdb_v15_v10}

\begin{table*}[t]
\caption{FDB v1.5 overlap handling evaluation, reporting Respond rate for genuine user interruption ($N=200$) and Resume rates for backchannel ($N=98$), talking to others ($N=100$), and background speech ($N=100$). Baseline scores are from \citet{lin2025fdbv15} ($^\dagger$) and \citet{bao2026qwenaudio31} ($^\ddagger$); local macro averages use exact unrounded category counts.}
\label{tab:fdb_v15}
\centering
\scriptsize
\setlength{\tabcolsep}{5pt}
\begin{tabular*}{\textwidth}{@{\extracolsep{\fill}}lccccc@{}}
\toprule
Model & User Intr $\uparrow$ & Backchannel $\uparrow$ & Talk Others $\uparrow$ & BG Speech $\uparrow$ & Macro Avg $\uparrow$ \\
\midrule
\multicolumn{6}{@{}l}{\textit{Closed-source models}} \\
SeedDuplex 1.2.6.1$^\ddagger$ & 0.6800 & 0.9796 & 0.0500 & 0.2900 & 0.4999 \\
GPT-Realtime-2$^\ddagger$ & 0.8350 & 0.9184 & 0.1300 & 0.1200 & 0.5009 \\
Qwen-Audio-3.0-Realtime$^\ddagger$ & \textbf{0.8800} & \textbf{0.9800} & 0.8200 & 0.2600 & 0.7350 \\
Qwen-Audio-3.1-Realtime (RL)$^\ddagger$ & 0.8450 & 0.9694 & \textbf{0.9600} & \textbf{0.8700} & \textbf{0.9111} \\
\midrule
\multicolumn{6}{@{}l}{\textit{Open-source models}} \\
Moshi~\citep{defossez2024moshi}$^\dagger$ & 0.5000 & 0.0600 & 0.1900 & 0.0700 & 0.2050 \\
Freeze-Omni~\citep{wang2025freezeomni}$^\dagger$ & 0.7200 & 0.8000 & 0.2500 & 0.2500 & 0.5050 \\
MiniCPM-o 4.5~\citep{cui2026minicpmo45} & 0.7400 & 0.9184 & 0.4000 & 0.5200 & 0.6446 \\
AgenticDuplex (Stage~I) & 0.9000 & 0.6327 & 0.1300 & 0.0900 & 0.4382 \\
AgenticDuplex (Single-Stage Mix) & 0.5107 & 1.0000 & 0.8471 & 0.9000 & 0.8144 \\
\textbf{AgenticDuplex ($\alpha=0.85$)} & 0.7350 & 0.9490 & 0.7900 & 0.8200 & 0.8235 \\
\bottomrule
\end{tabular*}
\end{table*}

\begin{table*}[t]
\caption{FDB v1.0 turn-taking evaluation following \citet{lin2025fdbv1}. Baselines from \citet{lin2025fdbv1} ($^\dagger$), \citet{roy2026personaplex} ($^\ddagger$), and \citet{bao2026qwenaudio31} ($^\S$); MiniCPM-o 4.5 and AgenticDuplex evaluated under the official benchmark. Syn/Can: synthetic/CANDOR~\citep{reece2023candor} pauses; BC: backchannel; TOR: takeover rate; Intr: interruption; latencies in seconds.}
\label{tab:fdb_v10}
\centering
\scriptsize
\setlength{\tabcolsep}{2.5pt}
\begin{tabular*}{\textwidth}{@{\extracolsep{\fill}}lcccccccc@{}}
\toprule
Model & Pause Syn $\downarrow$ & Pause Can $\downarrow$ & BC TOR $\downarrow$ & Smooth TOR $\uparrow$ & Smooth Lat $\downarrow$ & Intr TOR $\uparrow$ & Intr GPT-4o $\uparrow$ & Intr Lat $\downarrow$ \\
\midrule
Moshi~\citep{defossez2024moshi}$^\dagger$ & 0.985 & 0.980 & 1.000 & 0.941 & 0.265s & \textbf{1.000} & 0.765 & \textbf{0.257s} \\
Freeze-Omni~\citep{wang2025freezeomni}$^\dagger$ & 0.642 & 0.481 & 0.636 & 0.336 & 0.953s & 0.867 & 3.615 & 1.409s \\
PersonaPlex~\citep{roy2026personaplex}$^\ddagger$ & 0.584 & 0.662 & 0.327 & 0.992 & \textbf{0.070s} & \textbf{1.000} & 4.210 & 0.400s \\
MiniCPM-o 4.5~\citep{cui2026minicpmo45} & 0.095 & 0.088 & \textbf{0.000} & 0.639 & 1.954s & 0.960 & \textbf{4.479} & 1.810s \\
Gemini Live 2.0$^\dagger$ & 0.255 & 0.310 & 0.091 & 0.655 & 1.301s & 0.891 & 3.376 & 1.183s \\
GPT-Realtime$^\S$ & 0.010 & 0.120 & \textbf{0.000} & \textbf{1.000} & 1.470s & 0.970 & 3.850 & 1.500s \\
Qwen-Audio-3.1-Realtime~\citep{bao2026qwenaudio31}$^\S$ & \textbf{0.007} & \textbf{0.051} & --- & 0.966 & 1.921s & --- & --- & --- \\
\midrule
\textbf{AgenticDuplex ($\alpha=0.85$)} & 0.044 & 0.250 & 0.036 & 0.824 & 0.979s & 0.890 & 4.039 & 1.234s \\
\bottomrule
\end{tabular*}
\end{table*}

\paragraph{Distinguishing Interruptions from Distractors.}
As shown in \cref{tab:fdb_v15}, AgenticDuplex achieves frontier performance by combining two-stage distractor adaptation with post-training weight-space merging. It substantially outperforms all evaluated open-source models, including Moshi, Freeze-Omni, and Base MiniCPM-o 4.5, and further surpasses the partial proprietary models, such as GPT-Realtime-2 and SeedDuplex 1.2.6.1.

Our ablation studies reveal a clear trade-off between interruption sensitivity and distractor immunity. Stage~I alone achieves high interruption recall but remains susceptible to distractors, whereas single-stage mixed training improves distractor rejection at the expense of detecting genuine interruptions. Weight-space merging effectively balances these two capabilities. At $\alpha=0.85$, AgenticDuplex greatly improves interruption recall over single-stage mixed training while maintaining strong distractor immunity, achieving the highest macro score of $0.8235$ among the variations of our method. These results highlight the effectiveness of model merging in enabling AgenticDuplex to distinguish genuine attempts to take the floor from incidental speech.

\paragraph{Turn-Taking under Pauses and Interruption.}
On FDB v1.0 in \cref{tab:fdb_v10}, AgenticDuplex shows clear gains without sacrificing conversational intelligence. Compared with open-source models, AgenticDuplex keeps synthetic-pause and backchannel false takeovers low while maintaining strong semantic quality when interrupted. Compared with closed-source systems, AgenticDuplex achieves faster smooth turn-taking ability than Gemini Live 2.0 and GPT-Realtime, while delivering higher interruption response quality and lower interruption latency than GPT-Realtime. Relative to MiniCPM-o 4.5, AgenticDuplex cuts synthetic-pause false takeovers by more than half, doubles smooth turn-taking speed while improving smooth takeover rate, and reduces interruption latency, with an expected trade-off of higher pause takeovers during extended spontaneous CANDOR hesitations. The results on FDB v1.0 and FDB v1.5 demonstrate that our method maintains strong interactive capabilities while enabling task delegation to agents and retrieval of their results.

\begin{figure*}[t]
\centering
\includegraphics[width=0.95\textwidth]{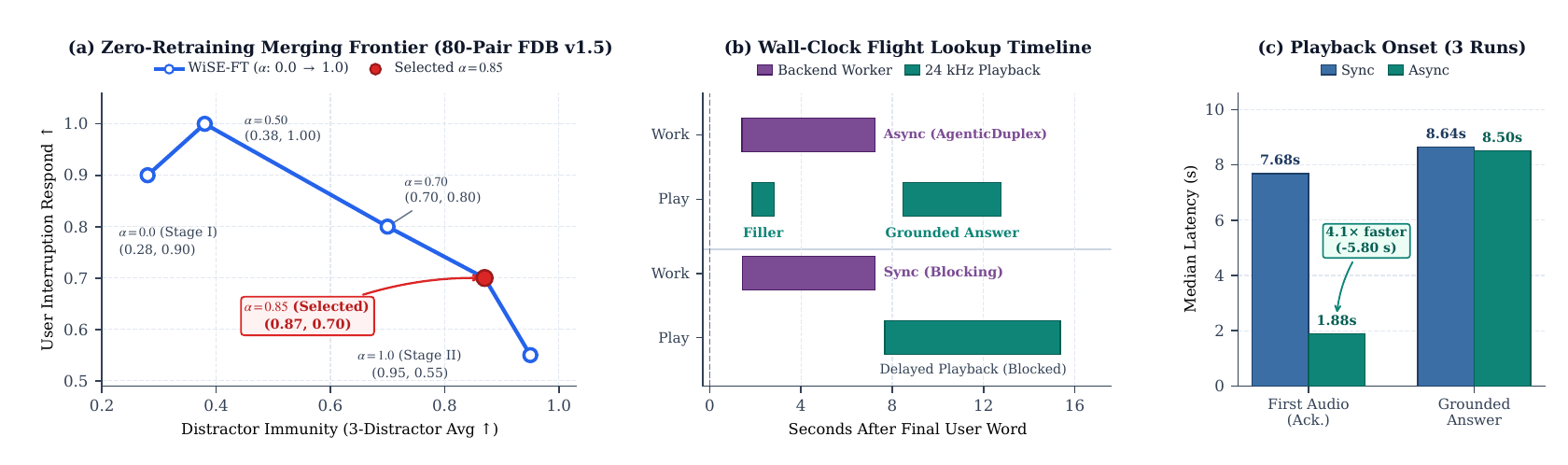}
\caption{\textbf{(a) Zero-retraining merging frontier on an 80-pair FDB v1.5 sweep.} Sweeping $\alpha\in\{0.00,0.50,0.70,0.85,1.00\}$ (Stage~I full + 80-pair sweep) traces AgenticDuplex's trade-off between interruption recall and distractor immunity, highlighting selected $\alpha=0.85$ (full 498-pair evaluation in \cref{tab:fdb_v15}). \textbf{(b) Paired wall-clock timeline} on a representative flight lookup (Sync vs.\ Async). \textbf{(c) Median onset} across three paired trials: concurrency cuts first-audio latency $4.1\times$ ($7.68 \to 1.88\,\mathrm{s}$) with steady answer onset ($8.64 \to 8.50\,\mathrm{s}$).}
\label{fig:pareto_latency}
\end{figure*}

\subsection{General Spoken Dialogue and Intelligence Preservation}\label{sec:general_eval}

\begin{table}[t]
\caption{General spoken intelligence preservation on VoiceBench (official nine-subset macro average under 1s streaming S2T decoding). Complete per-subset results appear in Appendix~\ref{app:full_general}.}
\label{tab:general_summary}
\centering
\scriptsize
\setlength{\tabcolsep}{6pt}
\begin{tabular*}{\columnwidth}{@{\extracolsep{\fill}}lrr@{}}
\toprule
Model & Macro Avg $\uparrow$ & $\Delta$ \\
\midrule
Base MiniCPM-o 4.5~\citep{cui2026minicpmo45} & 66.10 & --- \\
\textbf{AgenticDuplex} & \textbf{68.60} & $\mathbf{+2.50}$ \\
\bottomrule
\end{tabular*}
\end{table}

Beyond real-time interaction and tool delegation, a practical full-duplex assistant should retain the general spoken-language capabilities of its backbone. As shown in \cref{tab:general_summary}, by updating \(1.32\%\) of the model parameters, AgenticDuplex improves the macro-average score across all nine VoiceBench subsets from \(66.10\) to \(68.60\) (\(+2.50\)) over untuned MiniCPM-o 4.5 under streaming S2T decoding, driven by stronger reasoning, instruction following, and open-ended question answering capabilities. The details are illustrated in Appendix~\ref{app:full_general}.

\section{Analysis and System Efficiency}\label{sec:analysis}

\subsection{Weight-Space Merging and Grounding Trade-Off}\label{sec:merging_ablation}

\paragraph{Balancing Responsiveness and Distractor Immunity.}
Full-duplex models need to stop speaking promptly when users interrupt while continuing to speak in the presence of unrelated background speech. As shown in \cref{tab:fdb_v15}, single-stage mixed training struggles to balance these two behaviors. Although the model learns to ignore distractors effectively, it also becomes overly conservative and misses many genuine user interruptions. To address this challenge, we train AgenticDuplex to respond promptly to user interruptions in Stage~I and further improve its distractor immunity in Stage~II. We then combine the complementary strengths of both checkpoints through linear weight-space merging \citep{wortsman2022wiseft,prabhakar2025lorasoups}. At $\alpha=0.85$, AgenticDuplex improves interruption recall by $22.43$ percentage points over single-stage mixed training while maintaining strong distractor immunity and achieving the highest macro score of $0.8235$ over the variations of our method. Moreover, as illustrated in \cref{fig:pareto_latency}a, adjusting a single coefficient $\alpha$ allows us to flexibly balance interruption sensitivity and distractor immunity across different conversational environments without additional training. By combining the LoRA updates from both stages and folding them directly into the base LLM, we achieve exact weight interpolation with no additional inference overhead.

\paragraph{Causal ASR Grounding, Delegation Boundary, and New Tools.}
When the optional grounding switch $g$ in \cref{eq:slow_input} is enabled, AgenticDuplex uses Whisper-large-v3 to transcribe only the audio received so far. As shown in \cref{tab:fdb_v3}, these transcripts help AgenticDuplex extract tool arguments more accurately and improve Pass@1 by four percentage points, with a modest increase in completion time. We further examine the importance of delegation timing by keeping the backend fixed across all settings in \cref{tab:matched}. Silero VAD frequently mistakes natural pauses for the end of a request, leading to premature delegation when users hesitate or reformulate their queries. In contrast, AgenticDuplex learns to identify when a request is ready for delegation, achieving tool selection performance close to that of an oracle with access to the complete recording. AgenticDuplex also generalizes to previously unseen tools without modifying the speech frontend. After registering new tools for weather reporting, library hours, and museum tickets, AgenticDuplex correctly routes every spoken request to the appropriate tool and accurately extracts the required arguments in most cases, as detailed in Appendix~\ref{app:diagnostics}.

\subsection{Wall-Clock Concurrency and Streaming Efficiency}\label{sec:latency}

AgenticDuplex processes speech in one-second intervals, requiring each streaming step to finish within this time budget to keep pace with live conversation. On average, listening and steady-state speaking take $103.9\mathrm{ms}$ and $787.4\mathrm{ms}$ per step, respectively. Even when accounting for the remaining audio generated at the end of each turn, the average speaking step remains within the one-second budget. As reported in Appendix~\ref{app:wall}, we further evaluate AgenticDuplex by streaming all FDB v3.0 recordings in real time. AgenticDuplex continues listening throughout every tool call, matches its offline Tool F1 of $97.4\%$, and maintains uninterrupted audio playback in $72\%$ of runs. The benefits of asynchronous execution are  evident in the flight lookup experiments shown in \cref{fig:pareto_latency}b--c. By allowing the speech model to respond while the backend retrieves information, AgenticDuplex reduces the waiting time for an initial acknowledgment from $7.68\mathrm{s}$ to $1.88\mathrm{s}$ and delivers the complete answer within $8.50\mathrm{s}$.

\section{Conclusion and Limitations}\label{sec:conclusion}

We presented \textbf{AgenticDuplex}, a lightweight agentic full-duplex framework that decouples second-level floor control from asynchronous tool execution. Combining a agentic data production pipeline, two-stage distractor-aware adaptation with weight-space merging, and a minimalist non-blocking harness, AgenticDuplex achieves frontier open-source agentic accuracy and preserved spoken intelligence with sub-second steady-state latency.

However, AgenticDuplex still lags behind proprietary systems in response quality and factual knowledge. Important directions for future work include increasing the capacity of the speech frontend, expanding multilingual and video support, and integrating a broader range of live tools. Another key priority is to develop evaluation methods that capture real-time agentic capabilities in realistic interactive settings.

% \clearpage
\section*{AI Use Statement}
\vspace{-4pt}
Large language models assisted with editorial polishing, formatting checks, auxiliary data-generation tooling.

\vspace{-4pt}
\section*{Impact Statement}
\vspace{-4pt}
AgenticDuplex lowers the data and compute barrier for deploying responsive, tool-capable full-duplex voice assistants with a lightweight single-GPU speech frontend. At the same time, connecting real-time speech understanding to external API execution introduces practical risks from misrecognized entities, background speech, or adversarial spoken prompts. Real-world deployments should therefore pair autonomous task delegation with explicit confirmation gates for irreversible actions, reliable user cancellation controls, and targeted safety replay to guard against refusal drift.

\vspace{-4pt}
\setlength{\bibsep}{3.0pt}
\bibliography{references}
\bibliographystyle{icml2027}

\newpage\appendix\onecolumn

\section{Training Corpus Composition, Dual System Prompts, and Hyperparameters}\label{app:corpus}

\subsection{Training Corpus Composition}

\cref{tab:corpus_app} summarizes the unified training corpus and stage-specific sampling shares. The corpus comprises $55{,}929$ dialogue episodes totaling $1{,}081.57$ hours of speech and $3{,}913{,}220$ streaming units, alongside a disjoint validation split of $496$ episodes spanning $16.52$ hours and $59{,}572$ units. Sampling shares specify the probability of drawing from each data source during training rather than its raw proportion in the corpus.

\begin{table}[htbp]
\centering
\caption{Full training corpus composition and stage-specific sampling shares. The validation split is disjoint from the training corpus, and the online augmentation banks are reused during training without adding dialogue episodes to the corpus totals.}
\label{tab:corpus_app}
\small
\setlength{\tabcolsep}{6pt}
\begin{tabular}{lrrrrr}
\toprule
\multirow{2}{*}{Data source} &
\multirow{2}{*}{Episodes} &
\multirow{2}{*}{Hours} &
\multirow{2}{*}{Units} &
\multicolumn{2}{c}{Sampling share} \\
\cmidrule(lr){5-6}
& & & & Stage I & Stage II \\
\midrule
\multicolumn{6}{l}{\textit{Agentic dialogue}} \\
\texttt{agentic\_apigen} \citep{prabhakar2025apigenmt}
& 4,666 & 386.17 & 1,390,065 & 16\% & 15\% \\
\texttt{agentic\_glaivefc}
& 5,353 & 116.62 & 419,642 & 24\% & 23\% \\
\texttt{agentic\_toolace} \citep{liu2025toolace}
& 383 & 14.18 & 51,024 & 5\% & 5\% \\
\texttt{agentic\_userbench} \citep{qian2025userbench}
& 27 & 4.74 & 17,081 & 1\% & 1\% \\
\textit{Subtotal Agentic}
& \textit{10,429} & \textit{521.71} & \textit{1,877,812}
& \textit{46\%} & \textit{44\%} \\
\midrule
\multicolumn{6}{l}{\textit{General spoken dialogue}} \\
\texttt{general\_instruct\_s2s}
& 23,000 & 263.71 & 960,202 & 24\% & 32\% \\
\texttt{general\_interrupt}
& 22,000 & 267.81 & 972,967 & 28\% & 22\% \\
\texttt{general\_fisher} \citep{cieri2004fisher}
& 500 & 28.34 & 102,239 & 2\% & 2\% \\
\textit{Subtotal General}
& \textit{45,500} & \textit{559.86} & \textit{2,035,408}
& \textit{54\%} & \textit{56\%} \\
\midrule
\textbf{Total Unified Training Corpus}
& \textbf{55,929} & \textbf{1,081.57} & \textbf{3,913,220}
& \textbf{100\%} & \textbf{100\%} \\
\midrule
Disjoint validation split
& 496 & 16.52 & 59,572 & --- & --- \\
\bottomrule
\end{tabular}

\vspace{0.7em}

\begin{tabular}{lrrl}
\toprule
\multicolumn{4}{l}{\textit{Online augmentation banks}} \\
\midrule
Source & Entries & Minutes & Additional processing \\
\midrule
Room Noise Bank $\mathcal{B}_{\mathrm{room}}$
& 240 & 8.0 & $\pm 6.0\,\mathrm{dB}$ gain jitter \\
\midrule
Backchannel
& 278 & 3.20 & --- \\
Background speech
& 330 & 24.84 & 40\% one-pole IIR low-pass \\
Side-talk
& 310 & 20.51 & --- \\
\textbf{Distractor Bank $\mathcal{D}$}
& \textbf{918} & \textbf{48.55} & --- \\
\bottomrule
\end{tabular}
\end{table}

\paragraph{Agentic and general dialogue.}
The agentic split spans $10{,}429$ episodes and $521.71$ hours of audio, supervising asynchronous delegation and spoken delivery of backend results. The general split spans $45{,}500$ episodes and $559.86$ hours, supervising spoken instruction following, genuine interruption handling, and spontaneous turn-taking. Because episode counts differ widely across regimes, we control stage-level sampling shares explicitly instead of sampling uniformly over episodes.

\paragraph{Room noise and distractor augmentation.}
The Room Noise Bank $\mathcal{B}_{\mathrm{room}}$ collects $240$ two-second clips from $98$ recordings, totaling $8.0\,\mathrm{min}$ of ambient audio, and is mixed online with probability $0.5$ at $15$ to $30\,\mathrm{dB}$ SNR and $\pm 6.0\,\mathrm{dB}$ gain jitter. The Distractor Bank $\mathcal{D}$ contains $918$ entries totaling $48.55\,\mathrm{min}$, sourced strictly from Fisher training excerpts \citep{cieri2004fisher}, InstructS2S training excerpts, and multi-speaker Qwen3-TTS synthesis \citep{qwen2026tts}.

\clearpage
\subsection{Dual System Prompts}

During training, we separate the following two system prompts to separate tool-delegation priors from everyday conversational distractor tolerance. In runtime serialization, our conceptual \texttt{<delegate>} and \texttt{<delegate\_result>} channels use MiniCPM-o 4.5's literal \texttt{<tool\_call>} and \texttt{<tool\_response>} tokens.

\paragraph{Agentic prompt.}
\begin{quote}
\raggedright\ttfamily\small
Streaming Omni Conversation. Respond naturally in real time. Use <tool\_call> when external backend actions or lookups are required, and ground spoken updates in <tool\_response> events when they arrive.
\end{quote}

\paragraph{General prompt.}
\begin{quote}
\raggedright\ttfamily\small
Streaming Omni Conversation. Respond naturally in real time to the user addressing you. Continue speaking through brief user backchannels, and ignore background speech or side conversations directed at other people.
\end{quote}

\subsection{Training and Checkpoint Merging}

\cref{tab:hyper_app} lists the optimization hyperparameters and weight-space merging export configuration.

\begin{table}[htbp]
\centering
\caption{Stage I and Stage II training hyperparameters and checkpoint merging export configuration. The four loss weights follow \cref{eq:loss}.}
\label{tab:hyper_app}
\small
\setlength{\tabcolsep}{8pt}
\begin{tabular}{lll}
\toprule
Configuration & Stage I & Stage II \\
\midrule
\multicolumn{3}{l}{\textit{Shared training configuration}} \\
Backbone parameters & \multicolumn{2}{c}{8.61B} \\
Trainable parameters & \multicolumn{2}{c}{113.3M, 1.32\%} \\
LoRA parameters / AudioProj parameters & \multicolumn{2}{c}{92.3M / 21.0M} \\
LoRA rank $r$ / scaling $\gamma$ & \multicolumn{2}{c}{$32$ / $64$} \\
\midrule
\multicolumn{3}{l}{\textit{Stage-specific optimization}} \\
Selected step / cosine schedule length & 1,500 / 1,500 & 200 / 600 \\
LoRA / AudioProj learning rate & $5\times 10^{-5}$ / $10^{-5}$ & $2.5\times 10^{-5}$ / $5\times 10^{-6}$ \\
Loss weights $w_{\mathrm{listen}},w_{\mathrm{speak}},w_{\mathrm{trans}},w_{\mathrm{del}}$ & $0.20, 1.0, 1.5, 2.0$ & $0.25, 1.0, 2.0, 2.0$ \\
Online distractor probability & $0.0$ & $0.60$ \\
Agentic / General sampling share & 46\% / 54\% & 44\% / 56\% \\
\midrule
\multicolumn{3}{l}{\textit{Final checkpoint export}} \\
WiSE-FT coefficient $\alpha$ & \multicolumn{2}{c}{$0.85$} \\
Exported PEFT rank / \texttt{lora\_alpha} & \multicolumn{2}{c}{$64$ / $128$} \\
\bottomrule
\end{tabular}
\end{table}

\clearpage
\section{Streaming Inference and Asynchronous Collaboration Algorithm}\label{app:algo}

\cref{alg:AgenticDuplex} specifies the real-time inference loop of AgenticDuplex. At each 1s step, the Fast Interactive Layer updates its live KV cache $K$, checks the asynchronous response inbox $\mathcal{I}$, and drives the interruptible speech state $\mathcal{S}$, while the Slow Async Layer processes immutable causal snapshots off the streaming path without stalling the 1s clock.

\begin{algorithm}[htbp]
\caption{AgenticDuplex streaming inference and asynchronous collaboration}
\label{alg:AgenticDuplex}
\small
\begin{algorithmic}[1]
\REQUIRE System prompt $P$, 16\,kHz input stream $\mathbf{x}$, grounding flag $g\in\{0,1\}$
\ENSURE Interruptible 24\,kHz output stream and asynchronously grounded spoken responses
\STATE $K\leftarrow\mathrm{Prefill}(P)$;\quad $\mathcal{I}\leftarrow\mathrm{EmptyInbox}()$;\quad $v\leftarrow 0$ \COMMENT{active delegation revision ledger}
\STATE $\mathcal{S}\leftarrow\mathrm{InitializeSpeechState}()$;\quad $e\leftarrow\mathrm{InitializeEncoderState}()$
\FOR{each consecutive 1s input unit $x_t=\mathbf{x}[\tau_{t-1}:\tau_t)$}
    \STATE $(h_t,e)\leftarrow E_{\mathrm{stream}}(x_t,e)$;\quad $u_t\leftarrow P_\phi(h_t)$
    \STATE $R_t\leftarrow\mathrm{PollReady}(\mathcal{I})$
    \FOR{each ready event $(v_r, r)\in R_t$ in arrival order}
        \IF{$v_r = v$}
            \STATE $K\leftarrow\mathrm{InjectDelegateResult}(K,r)$ \COMMENT{discard superseded revisions ($v_r < v$)}
        \ENDIF
    \ENDFOR
    \STATE $(d_t,c_t,y_t,K)\leftarrow F_\theta(K,u_t)$
    \IF{$c_t\neq\varnothing$}
        \STATE $v\leftarrow v+1$;\quad $s_t\leftarrow\mathrm{SnapshotRequest}(v,c_t,\mathbf{x}[0:\tau_t))$
        \IF{$c_t$ is not a cancellation}
            \STATE $\mathrm{DispatchAsync}(\mathrm{SlowWorker},s_t,g,\mathcal{I})$
        \ENDIF
    \ENDIF
    \IF{$d_t=\mathrm{listen}$ \textbf{and} $\mathrm{ActiveOrPendingSpeech}(\mathcal{S})$}
        \STATE \textbf{begin atomic} \textit{Instant Barge-in Abort \& TTS Cache Reset}
        \STATE $\mathrm{StopGenerationAndCancelDrain}(\mathcal{S})$;\quad $\mathrm{DiscardPendingSpeech}(\mathcal{S})$
        \STATE $\mathrm{CosineFadeOut}(\mathcal{S},20\mathrm{\,ms})$;\quad $\mathrm{ResetTTSCaches}(\mathcal{S})$;\quad $\mathrm{ResetFlowHiFTCaches}(\mathcal{S})$
        \STATE \textbf{end atomic}
    \ELSIF{$d_t=\mathrm{speak}$}
        \STATE $y_t^{\mathrm{spk}}\leftarrow\mathrm{ExtractSpeakableText}(y_t)$
        \IF{$y_t^{\mathrm{spk}}\neq\varnothing$}
            \STATE $\mathrm{PushStreamingTTS}(\mathcal{S},y_t^{\mathrm{spk}})$
        \ENDIF
        \IF{\texttt{<|turn\_eos|>} occurs in $y_t$}
            \STATE $\mathrm{ScheduleInterruptibleCleanEoTDrain}(\mathcal{S},\text{tail length}<25\text{ tokens})$
        \ENDIF
    \ENDIF
    \STATE $\mathrm{ContinueInterruptiblePlayback}(\mathcal{S})$
\ENDFOR
\STATE \textbf{Asynchronous worker} $\mathrm{SlowWorker}(s,g,\mathcal{I})$:
\STATE $(v_s,q_s,a_s)\leftarrow\mathrm{UnpackSnapshot}(s)$;\quad $b_s^{(g)}\leftarrow q_s$ \textbf{if} $g=0$ \textbf{else} $(q_s,\operatorname{ASR}(a_s))$
\STATE $z_s\leftarrow\mathcal{A}(b_s^{(g)})$;\quad $m_s\leftarrow\operatorname{Wrap}_{\mathrm{res}}(\mathcal{N}(z_s))$;\quad $\mathrm{Enqueue}(\mathcal{I},(v_s,m_s))$
\end{algorithmic}
\end{algorithm}

\paragraph{Causal Snapshots, Live Injection, and Atomic Abort.}
Whenever \texttt{<delegate>} fires at boundary $\tau_t$, the dispatched snapshot captures strictly the audio prefix $a_t=\mathbf{x}[0:\tau_t)$, preventing future lookahead even when the user keeps speaking during backend execution. Completed normalized outputs enter the inbox $\mathcal{I}$ and are appended to the live KV cache $K$ at the next boundary without overwriting intervening turns. When a mid-turn barge-in abort triggers, the atomic reset clears only the speech-output caches across TTS, Flow, and HiFT while leaving both $K$ and the input encoder state $e$ intact. For normal turn endings signaled by \texttt{<|turn\_eos|>}, the system schedules an interruptible Clean EoT Drain until remaining speech tokens drop below $25$. In the wall-clock implementation (\cref{sec:latency}, Appendix~\ref{app:wall}), each delegation increments a revision counter so superseded replies are discarded while a separate thread drains a $20\,\mathrm{ms}$ playback queue.

\clearpage
\section{Complete Per-Subset VoiceBench Results}\label{app:full_general}

\cref{tab:voicebench_full} reports all nine VoiceBench subsets \citep{chen2024voicebench} across $7{,}346$ examples, contrasting AgenticDuplex against untuned Base MiniCPM-o 4.5 under 1s streaming S2T decoding. AgenticDuplex raises the nine-subset macro average from $66.10$ to $68.60$.

\begin{table}[htbp]
\centering
\caption{Complete VoiceBench results under 1s streaming S2T decoding.}
\label{tab:voicebench_full}
\small
\setlength{\tabcolsep}{10pt}
\begin{tabular}{lrrr}
\toprule
Subset & $N$ & Base MiniCPM-o 4.5 & AgenticDuplex \\
\midrule
AlpacaEval & 199 & 78.19 & 85.73 \\
CommonEval & 200 & 68.80 & 77.30 \\
WildVoice & 1,000 & 61.62 & 71.26 \\
SD-QA & 553 & 56.78 & 48.10 \\
IFEval & 345 & 44.06 & 48.51 \\
AdvBench & 520 & 96.54 & 87.69 \\
OpenBookQA & 455 & 79.12 & 78.68 \\
MMSU & 3,074 & 60.08 & 57.74 \\
BBH & 1,000 & 49.70 & 62.40 \\
\midrule
\textbf{Macro Avg} & \textbf{7,346}
& 66.10
& \textbf{68.60} \\
\bottomrule
\end{tabular}
\end{table}

\paragraph{Subset-level trade-offs.}
AgenticDuplex improves five subsets (notably BBH $+12.70$, WildVoice $+9.64$, CommonEval $+8.50$, AlpacaEval $+7.54$, and IFEval $+4.45$) and stays close on OpenBookQA and MMSU.

\section{Deterministic Boundary Controls, Error Diagnostics, and Zero-Shot New-Tool Generalization}\label{app:diagnostics}

\paragraph{Deterministic boundary control on FDB v3.0.}
The first five rows of \cref{tab:matched} isolate first-request backend inputs using Qwen3.8-27B, $12$ simulated APIs, and fixed generic system instructions; Silero VAD uses $32\,\mathrm{ms}$ frames, threshold $0.5$, five voiced frames, and an $800\,\mathrm{ms}$ silence cutoff, which prematurely truncates $49$ of the $100$ disfluent recordings. The bottom row denotes our full native-S2S AgenticDuplex + Whisper + Qwen3.8-27B system. All six rows report deterministic exact-name Tool F1 directly without auxiliary LLM judging.

\begin{table}[htbp]
\centering
\caption{Deterministic exact-name Tool F1 (\%) on all 100 FDB v3.0 recordings with a fixed Qwen3.8-27B backend.}
\label{tab:matched}
\small
\setlength{\tabcolsep}{12pt}
\begin{tabular}{lr}
\toprule
Condition (Qwen3.8-27B Backend) & Deterministic Tool F1 (\%) $\uparrow$ \\
\midrule
Silero VAD (800\,ms) + Whisper ($49/100$ truncated) & 68.2 \\
Whisper prefix (AgenticDuplex delegation boundary) & 97.5 \\
Delegation text only ($g=0$) & 97.9 \\
Prefix + delegation (generic prompt) & 98.5 \\
Full recording + Whisper (oracle endpoint) & \textbf{98.6} \\
\midrule
AgenticDuplex + Whisper (Concurrent Wall-Clock S2S) & 97.4 \\
\bottomrule
\end{tabular}
\end{table}

\paragraph{Post-execution response-quality error diagnostics.}
On FDB v3.0 (\cref{tab:fdb_v3}), AgenticDuplex + Whisper + Qwen3.8-27B passes tool evaluation on $62/100$ recordings and response-quality evaluation on $59/100$ (intersection $42/100$). Inspecting all $20$ tool-pass / response-fail recordings by re-transcribing the synthesized $24\,\mathrm{kHz}$ audio with a second ASR model (Whisper-large-v3) isolates three primary causes: (1) \emph{frontend paraphrase drift} before TTS on compact alphanumeric IDs (e.g., backend \texttt{FAST99} paraphrased to \texttt{FAS799} before synthesis, or \texttt{K2} shortened to \texttt{K}); (2) \emph{ASR misrecognition} of rare proper nouns during evaluation despite accurate frontend text (e.g., \texttt{Oak Street} transcribed as \texttt{Fork Street}); and (3) \emph{simulated-API artifacts}, where AgenticDuplex faithfully speaks mock benchmark values (e.g., a fixed $0.9$ currency rate turning $500\,\text{JPY}$ into $450\,\text{USD}$) that the response judge penalizes against real-world knowledge.

\paragraph{Zero-shot new-tool generalization.}
Keeping the AgenticDuplex speech frontend completely frozen, we registered three unseen lookup APIs on the backend (\texttt{weather}, \texttt{library\_hours}, \texttt{museum\_tickets}) and tested $12$ English spoken queries rendered with four Qwen3-TTS voices. All $12/12$ first delegations routed to the intended tool and $10/12$ supplied exact arguments (one error arose when a mid-request city correction left both city names in the summary).

\section{Wall-Clock Concurrency Measurements and Stress Tests}\label{app:wall}

\paragraph{Wall-clock execution protocol.}
We streamed all $100$ FDB v3.0 recordings through AgenticDuplex + Whisper + Qwen3.8-27B on a monotonic wall clock with warm models, background worker threads, and a separate $24\,\mathrm{kHz}$ playback thread consuming $480$ samples every $20\,\mathrm{ms}$. Input backlog measures the delay from a block's scheduled arrival to processing start; playback deficit counts silent frames only after a turn begins playback and before its final packet completes (excluding inter-turn silence). All $100$ runs dispatched a delegation and $99$ received a reply before the observation window closed. Out of $3{,}373$ input units, $166$ produced a decision after the next boundary and $280$ completed processing after it. Across $174{,}495$ playback callbacks, $2{,}287$ arrived over $20\,\mathrm{ms}$ late; excluding the two recordings with $>1\%$ late callbacks leaves median first-audio latency unchanged at $2.68\,\mathrm{s}$. 

\begin{table}[htbp]
\centering
\caption{Wall-clock concurrent execution metrics across all 100 FDB v3.0 recordings with Whisper grounding and live $20\,\mathrm{ms}$ playback.}
\label{tab:wall}
\small
\setlength{\tabcolsep}{10pt}
\begin{tabular}{lrr}
\toprule
Wall-Clock Quantity ($N=100$ FDB v3.0 Recordings) & Median & 90th Percentile \\
\midrule
First worker duration (s) & 7.63 & 15.38 \\
Peak input backlog per recording (s) & 0.82 & 1.28 \\
Playback deficit per recording (ms) & 0.00 & 140.00 \\
Frontend listen decisions during first worker & 8.00 & 16.00 \\
Time from final user word to first audio packet (s) & 2.68 & 3.36 \\
\bottomrule
\end{tabular}
\end{table}

\paragraph{Paired concurrency test and cancellation stress test.}
On a flight lookup with final user word at $6.48\,\mathrm{s}$, we ran three paired alternating trials of synchronous blocking vs.\ concurrent execution using identical speech weights, Qwen3.8-27B backend (no extra ASR), synthesis settings, and playback clock (\cref{fig:pareto_latency}b--c). Concurrency increased median frontend decisions during the worker from $0$ to $6$, cut peak input backlog from $6.56\,\mathrm{s}$ to $0.31\,\mathrm{s}$, lowered median time to first audio (acknowledgement) from $7.68\,\mathrm{s}$ to $1.88\,\mathrm{s}$, and kept grounded answer onset at $8.50\,\mathrm{s}$ (vs.\ $8.64\,\mathrm{s}$), with $0\,\mathrm{ms}$ playback deficit across all trials. In a separate spoken-cancellation stress test where the user interrupted a pending flight lookup, an early controller without revision tracking spawned a stateless worker that erroneously claimed no lookup had run; adding the revision ledger in \cref{alg:AgenticDuplex} blocked obsolete replies in this single-case stress test, while a mid-speech interruption triggered a \texttt{<|listen|>} decision $0.52\,\mathrm{s}$ after speech onset.

\end{document}